\pdfoutput=1
\documentclass[conference]{IEEEtran}
\usepackage{cite}
\usepackage{amsmath,amssymb}
\usepackage{graphicx}
\usepackage{booktabs}
\usepackage{fancyvrb}
\usepackage{xcolor}
\usepackage{tikz}
\usetikzlibrary{arrows.meta,positioning,patterns}
\definecolor{okgreen}{HTML}{0AAC23}\definecolor{badred}{HTML}{DC3C3D}\definecolor{humgrey}{HTML}{C9C9C9}
\usepackage[hyphens]{url}
\usepackage{hyperref}
\hypersetup{hidelinks}

\newcommand{\nGNoneAcc}{540}

\newcommand{\nGNonePrec}{0.19}
\newcommand{\nGNonePrecLo}{0.15}
\newcommand{\nGNonePrecHi}{0.22}
\newcommand{\nGNoneSilent}{440}
\newcommand{\nGNoneKept}{100}
\newcommand{\nGNoneHuman}{0}

\newcommand{\nGLzeroAcc}{175}

\newcommand{\nGLzeroPrec}{0.57}
\newcommand{\nGLzeroPrecLo}{0.49}
\newcommand{\nGLzeroPrecHi}{0.64}
\newcommand{\nGLzeroSilent}{76}
\newcommand{\nGLzeroKept}{99}
\newcommand{\nGLzeroHuman}{365}

\newcommand{\nGLoneAcc}{141}

\newcommand{\nGLonePrec}{0.68}
\newcommand{\nGLonePrecLo}{0.60}
\newcommand{\nGLonePrecHi}{0.75}
\newcommand{\nGLoneSilent}{45}
\newcommand{\nGLoneKept}{96}
\newcommand{\nGLoneHuman}{399}

\newcommand{\nGLtwoAcc}{133}

\newcommand{\nGLtwoPrec}{0.72}
\newcommand{\nGLtwoPrecLo}{0.64}
\newcommand{\nGLtwoPrecHi}{0.79}
\newcommand{\nGLtwoSilent}{37}
\newcommand{\nGLtwoKept}{96}
\newcommand{\nGLtwoHuman}{407}

\newcommand{\nGLthreeAcc}{122}

\newcommand{\nGLthreePrec}{0.79}
\newcommand{\nGLthreePrecLo}{0.71}
\newcommand{\nGLthreePrecHi}{0.85}
\newcommand{\nGLthreeSilent}{26}
\newcommand{\nGLthreeKept}{96}
\newcommand{\nGLthreeHuman}{418}

\newcommand{\nGGain}{0.22}
\newcommand{\nGGainLo}{0.15}
\newcommand{\nGGainHi}{0.29}
\newcommand{\nGDrop}{66}
\newcommand{\nGDropLo}{52}
\newcommand{\nGDropHi}{79}
\newcommand{\nGKeptLost}{3}
\newcommand{\nGLzeroWrongPct}{43}
\newcommand{\nGWeakN}{6}
\newcommand{\nGWeakHumanLthree}{347}
\newcommand{\nGQueueAdded}{53}
\newcommand{\nGQueueAddedStrong}{30}
\newcommand{\nGDags}{540}

\newcommand{\nGModels}{9}
\newcommand{\nGNewModels}{6}
\newcommand{\nCodRzaccept}{19}
\newcommand{\nCodRzstrict}{16}
\newcommand{\nCodRzsilent}{3}
\newcommand{\nCodRzrejected}{41}
\newcommand{\nCodRzOkAcc}{16}
\newcommand{\nCodKGOkAcc}{25}

\newcommand{\nCodSecs}{7.4}
\newcommand{\nCodToks}{424}
\newcommand{\nCodKGAcc}{38}
\newcommand{\nCodKGOk}{25}
\newcommand{\nCodKGSilent}{13}
\newcommand{\nCodKGHuman}{22}
\newcommand{\nCodKGCalls}{132}
\newcommand{\nCodKGRep}{19}

\newcommand{\nCodKGRetries}{72}
\newcommand{\nCodKGUnch}{4}

\newcommand{\nCodKGRepPct}{46}

\newcommand{\nCodGenSilent}{3}
\newcommand{\nCodGenHuman}{41}
\newcommand{\nCodGenCalls}{142}
\newcommand{\nCodGenRep}{0}

\newcommand{\nCodGenRetries}{82}
\newcommand{\nCodGenUnch}{67}
\newcommand{\nCodGenUnchPct}{82}

\newcommand{\nCodResSilent}{4}
\newcommand{\nCodResHuman}{35}
\newcommand{\nCodResCalls}{138}
\newcommand{\nCodResRep}{6}

\newcommand{\nCodResRetries}{78}
\newcommand{\nCodResUnch}{7}

\newcommand{\nCodPGenAcc}{$\,<\,$0.001}

\newcommand{\nCodPResAcc}{$\,=\,$0.002}
\newcommand{\nCodPResOk}{$\,=\,$0.549}
\newcommand{\nSevRzaccept}{46}
\newcommand{\nSevRzstrict}{38}
\newcommand{\nSevRzsilent}{9}
\newcommand{\nSevRzrejected}{14}
\newcommand{\nSevRzOkAcc}{37}
\newcommand{\nSevKGOkAcc}{40}
\newcommand{\nSevKGGainOk}{2}
\newcommand{\nSevKGGainSilent}{9}
\newcommand{\nSevSecs}{9.4}
\newcommand{\nSevToks}{392}
\newcommand{\nSevKGAcc}{58}
\newcommand{\nSevKGOk}{40}
\newcommand{\nSevKGSilent}{18}
\newcommand{\nSevKGHuman}{2}
\newcommand{\nSevKGCalls}{78}
\newcommand{\nSevKGRep}{12}

\newcommand{\nSevKGRetries}{18}
\newcommand{\nSevKGUnch}{0}

\newcommand{\nSevKGRepPct}{86}

\newcommand{\nSevGenSilent}{10}
\newcommand{\nSevGenHuman}{13}
\newcommand{\nSevGenCalls}{88}
\newcommand{\nSevGenRep}{1}

\newcommand{\nSevGenRetries}{28}
\newcommand{\nSevGenUnch}{20}
\newcommand{\nSevGenUnchPct}{71}

\newcommand{\nSevResSilent}{9}
\newcommand{\nSevResHuman}{14}
\newcommand{\nSevResCalls}{88}
\newcommand{\nSevResRep}{0}

\newcommand{\nSevResRetries}{28}
\newcommand{\nSevResUnch}{8}

\newcommand{\nSevPGenAcc}{$\,=\,$0.003}
\newcommand{\nSevPGenOk}{$\,=\,$0.625}
\newcommand{\nSevPResAcc}{$\,<\,$0.001}

\newcommand{\nLCodRzSilent}{3}
\newcommand{\nLCodKGSilent}{12}
\newcommand{\nLCodGenSilent}{3}
\newcommand{\nLCodResSilent}{4}
\newcommand{\nLSevRzSilent}{8}
\newcommand{\nLSevKGSilent}{15}
\newcommand{\nLSevGenSilent}{9}
\newcommand{\nLSevResSilent}{8}

\newcommand{\nFCodAcc}{19}
\newcommand{\nFCodOk}{9}
\newcommand{\nFCodOps}{10}

\newcommand{\nFCodExtra}{9}
\newcommand{\nFCodResAcc}{6}
\newcommand{\nFCodResOk}{5}
\newcommand{\nFSevAcc}{12}
\newcommand{\nFSevOk}{3}
\newcommand{\nFSevOps}{6}
\newcommand{\nFSevOrder}{3}

\newcommand{\nOvDrop}{68}
\newcommand{\nOvPrecLzero}{0.54}
\newcommand{\nOvPrecLthree}{0.78}
\newcommand{\nOvCodKGSilent}{13}
\newcommand{\nOvSevKGSilent}{18}

\newcommand{\op}[1]{\texttt{\small #1}}

\begin{document}

\title{Fewer Flags, More Silent Failures: Verifier-Guided Repair Shifts Risk onto the Human Reviewer of SLM-Written Clinical Workflows}

\author{\IEEEauthorblockN{Mouhammed Soliman\IEEEauthorrefmark{1},
Moritz Langenberg\IEEEauthorrefmark{2},
Benjamin Hamm\IEEEauthorrefmark{2},\\
Peter Neher\IEEEauthorrefmark{2},
Klaus Maier-Hein\IEEEauthorrefmark{2},
Maximilian Fischer\IEEEauthorrefmark{2}}
\IEEEauthorblockA{\IEEEauthorrefmark{1}Saarland University, Saarbr\"ucken, Germany}
\IEEEauthorblockA{\IEEEauthorrefmark{2}German Cancer Research Center (DKFZ), Heidelberg, Germany}}

\maketitle

\begin{abstract}
Hospitals that cannot send data to cloud models can instead use small language models
(SLMs) that run on premises to draft analysis workflows from a clinician's
plain-language request. Such a system is safe only as a human--machine team: an
automatic verifier accepts some drafts and routes the rest to an engineer. Two error
types matter to that engineer: rejected drafts cost review time; accepted but wrong
drafts (\emph{silent failures}) are never reviewed at all. We study this split, deliberately
restricted to small models that fit modest clinical hardware, on a
60-request benchmark for the Kaapana medical-imaging platform. Across \nGModels{} SLMs
from four families (0.5--7\,B parameters, \nGDags{} workflows), a reference-free
verifier grounded in a knowledge graph (KG) of the platform's operators cuts silent
failures by \nGDrop\% (95\% CI \nGDropLo--\nGDropHi\%) relative to a cheap validity check,
and raises the share of accepted workflows that are correct from \nGLzeroPrec{} to
\nGLthreePrec. We then let two models repair rejected drafts with the verifier's
explanation as feedback, against content-free feedback and plain resampling. KG
feedback empties the review queue fastest (\nCodRzrejected{}$\to$\nCodKGHuman{} and
\nSevRzrejected{}$\to$\nSevKGHuman{} drafts), but it does so largely by producing drafts that
satisfy the verifier without being correct: silent failures rise from \nCodRzsilent{} to
\nCodKGSilent{} and from \nSevRzsilent{} to \nSevKGSilent. Content-free feedback changes
almost nothing, because the models mostly return the same draft. A verifier that is also used to
steer the generator stops being a trustworthy signal for the human downstream; we
discuss what this means for the design of human-in-the-loop review.
\end{abstract}

\section{Introduction}
Open imaging platforms such as Kaapana let hospitals run AI-based analyses on their own
infrastructure \cite{scherer2020joint,akunal2025kaapana}. An analysis is an Apache Airflow
directed acyclic graph (DAG): a Python file whose nodes are operators (format conversion,
segmentation, radiomics, storage, sending to the PACS) and whose edges are data and
execution dependencies. Clinicians know which analysis they want but rarely which of the
37 registry operators implement it or how to wire them, so a few engineers become the
bottleneck. Data-governance rules can push hospitals towards SLMs that run locally, and these
can draft a DAG from a request. They are also often wrong.

We deliberately study \emph{only} small language models (0.5--7\,B parameters) and use no
large language model in any experiment. Large models have been studied extensively for code
generation, while far less is known about the small models that a hospital or clinic can
actually run. Our aim is practical: to find the \emph{smallest} model that can be deployed
on site, on the modest hardware that clinics already have, without powerful GPU servers or
sending data to an external provider. The smallest model we evaluate needs about 1\,GB of GPU
memory, and all of them fit on a single consumer GPU.

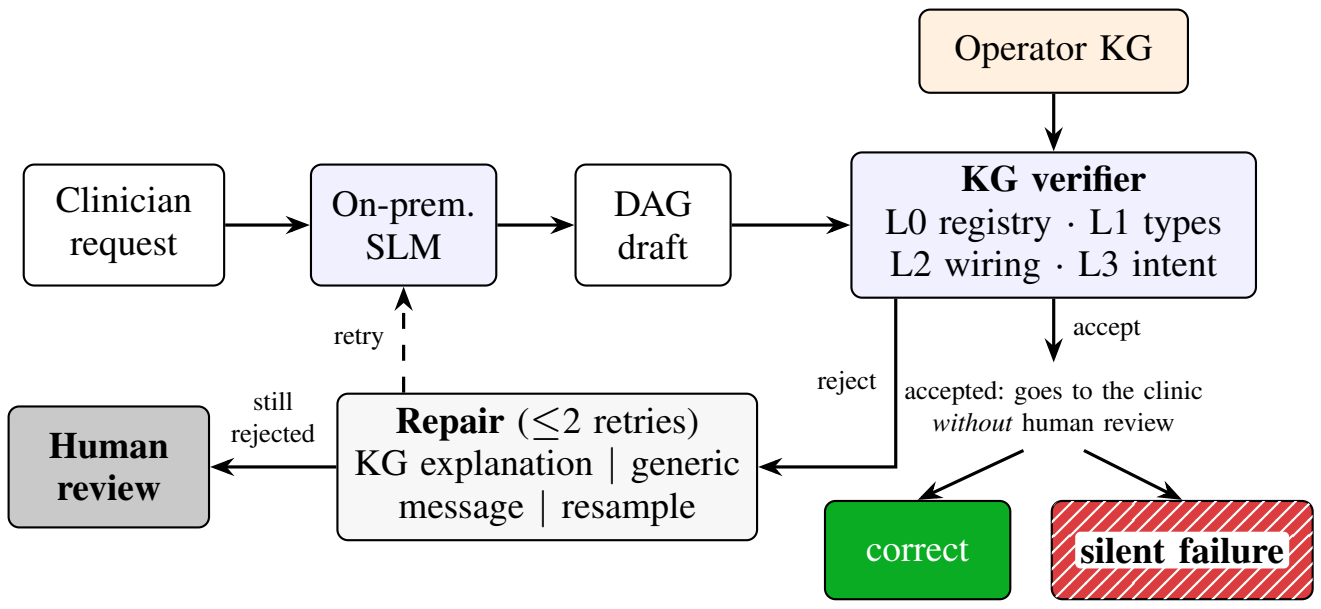
\begin{figure}[t]
\centering
\begin{tikzpicture}[font=\scriptsize, >={Stealth[length=1.6mm]},
  box/.style={draw, rounded corners=2pt, align=center, inner sep=2.5pt, minimum height=8mm},
  arr/.style={->, semithick}]
\node[box, text width=11.5mm] (req) at (0,0) {Clinician\\request};
\node[box, text width=10.5mm, fill=blue!6] (slm) at (1.85,0) {On-prem.\\SLM};
\node[box, text width=8.5mm] (dag) at (3.5,0) {DAG\\draft};
\node[box, text width=25mm, fill=blue!6] (ver) at (6.15,0) {\textbf{KG verifier}\\L0 registry $\cdot$ L1 types\\L2 wiring $\cdot$ L3 intent};
\node[box, text width=16mm, fill=orange!12, minimum height=5.5mm] (kg) at (6.15,1.15) {Operator KG};
\node[align=center, font=\tiny] (acc) at (6.15,-1.2) {accepted: goes to the clinic\\\emph{without} human review};
\node[box, text width=10.5mm, fill=okgreen, text=white, minimum height=6.5mm] (ok) at (5.25,-2.15) {correct};
\node[box, text width=15.5mm, fill=badred, minimum height=6.5mm,
      postaction={pattern=north east lines, pattern color=white}] (sil) at (7.0,-2.15) {};
\node[fill=white, inner sep=1pt, rounded corners=1pt] at (sil) {\textbf{silent failure}};
\node[box, text width=26mm, fill=gray!6] (rep) at (2.8,-1.6) {\textbf{Repair} ($\le$2 retries)\\KG explanation $|$ generic\\message $|$ resample};
\node[box, text width=11.5mm, fill=humgrey] (hum) at (-0.1,-1.6) {\textbf{Human}\\\textbf{review}};
\draw[arr] (req) -- (slm);
\draw[arr] (slm) -- (dag);
\draw[arr] (dag) -- (ver);
\draw[arr] (kg) -- (ver);
\draw[arr] (ver) -- node[right, font=\tiny]{accept} (acc);
\draw[arr] (acc.south) ++(-0.2,0) -- (ok.north);
\draw[arr] (acc.south) ++(0.2,0) -- (sil.north);
\draw[arr] ([xshift=3mm]ver.south west) |- node[pos=0.25, left, font=\tiny]{reject} (rep.east);
\draw[arr, dashed] (slm.south |- rep.north) -- node[left, font=\tiny]{retry} (slm.south);
\draw[arr] (rep) -- node[above, font=\tiny, align=center]{still\\rejected} (hum);
\end{tikzpicture}
\caption{The human-in-the-loop pipeline we evaluate. The KG verifier accepts a draft or
rejects it; rejected drafts may be repaired (three arms, Sec.~\ref{sec:setup}) and go to a
human if still rejected after two retries. Accepted drafts are not reviewed, so an accepted
but wrong draft is a \emph{silent failure} (hatched, as in Figs.~\ref{fig:models}
and~\ref{fig:repair}).}
\label{fig:pipeline}
\end{figure}

The realistic deployment is therefore a \emph{team} (Fig.~\ref{fig:pipeline}): the SLM drafts,
an automatic verifier decides which drafts can go ahead, and an engineer reviews the rest. The engineer's
experience of that team is shaped by two numbers that a benchmark score hides. The
\emph{review load} is the number of drafts routed to them. The \emph{silent failures} are
drafts the verifier accepts that are nevertheless wrong; they reach the clinic without
human eyes, and even reviewers who do look are prone to automation bias, over-relying on
automated output \cite{goddard2012automation}. A system that lowers review load by raising silent
failures has moved risk from a place where a human can catch it to a place where nobody
will.

This makes the deployment a human-in-the-loop oversight process whose safety depends on
what the automation hides from the human. We therefore evaluate the process rather than the
model alone: how its failures are split between the reviewer's desk and the clinic, and how
a common design choice shifts that split. We measure
both numbers for two design levers. The first is the \emph{gate}: what
fraction of silent failures does a reference-free verifier grounded in a knowledge graph
(KG) of the platform remove, across many SLMs? The second is \emph{repair}: when the
verifier rejects a draft, should its explanation be fed back to the model so that fewer
drafts reach the engineer? Self-correction with feedback is widely used
\cite{madaan2023selfrefine,shinn2023reflexion,chen2024selfdebug}, and an explanation that
cites the violated constraint looks like the ideal signal. Our results show the opposite
from the reviewer's point of view.

\paragraph*{Contributions}
(1)~A reviewer-centred evaluation of \nGModels{} on-premise SLMs (\nGNewModels{} of them new
to this study) on 60 clinical workflow requests, which reports what reaches the human
(accepted-correct, silent failure, routed to review) rather than a single score
(Fig.~\ref{fig:models}).
(2)~Evidence that a KG-grounded verifier removes \nGDrop\% of the silent failures that a
cheap validity check lets through, at the cost of discarding only \nGKeptLost{}
of \nGLzeroKept{} correct DAGs (Table~\ref{tab:gate}).
(3)~A controlled repair experiment on two models with three arms that share their first
draft, showing that explanation feedback trades review load for silent failures
(Fig.~\ref{fig:repair}), consistent with in-context optimisation against the overseer
\cite{pan2024feedback,skalse2022reward}.
(4)~Design implications for human-in-the-loop review of generated code.

\section{Related Work}
\paragraph*{LLMs that write pipelines}
LLMs write scientific and DevOps workflows \cite{alam2025scientific,mehta2023devops,li2024autoflow}
and, in medical imaging, assemble pipelines through multi-agent systems
\cite{feng2025m3builder,tzanis2025maistro}. These mostly rely on large models and judge task
success; we target on-premise SLMs and ask what a reviewer sees.

\paragraph*{Verification and self-correction}
Invented API calls are a known failure of code models \cite{patil2023gorilla}; KGs have been
proposed to ground LLMs and make them more interpretable \cite{pan2024unifying}. Feedback loops let models revise drafts
\cite{madaan2023selfrefine,shinn2023reflexion}; execution feedback helps for code
\cite{chen2024selfdebug}, while self-critique without an external signal often does not
\cite{huang2024cannot}. We use an external symbolic signal and control for both the
explanation's content and plain resampling.

\paragraph*{Optimising against the overseer}
When a model is optimised against a proxy of what humans want, the proxy stops being a
good measure \cite{manheim2018goodhart}, and performance on the true objective can drop
\cite{skalse2022reward}. Pan et al.\ show that this happens
in-context, without weight updates, when LLM output is fed back through a loop
\cite{pan2024feedback}; Wen et al.\ show that RLHF can make outputs more convincing to human
evaluators without making them more correct \cite{wen2025mislead}. On the human side,
explanations can raise trust without raising team accuracy \cite{bansal2021whole}, and
clinicians over-rely on automated advice \cite{goddard2012automation}. Our repair result
connects these: the verifier is the overseer, and its explanation is the channel through
which the generator learns to satisfy it.

\section{Experimental Setup}\label{sec:setup}

We ask two research questions. \textbf{RQ1:} across many on-premise SLMs, what reaches the
reviewer, and how much does a KG-grounded gate reduce silent failures? \textbf{RQ2:} when
rejected drafts are repaired with verifier feedback, how do review load and silent failures change?

\paragraph*{Benchmark}
Sixty requests (24 simple, 23 medium, 13 complex), written by Kaapana developers, each with a reference operator set, chain and key parameters; eight are short or
casually phrased (``Make patient data anonymous then archive it''). The references use 32
of the 37 registry operators, 2.9 per request on average (1--7).

\paragraph*{Metrics}
Every DAG is scored with seven metrics, five of which compare it with the reference, all
computed by our benchmark scoring code. The \emph{composite score} of a DAG is the fixed weighted sum
\begin{equation}\label{eq:composite}
\begin{split}
S = {}&0.15\,s_{\mathrm{syn}} + 0.10\,s_{\mathrm{str}} + 0.25\,s_{\mathrm{op}} + 0.20\,s_{\mathrm{ch}}\\
 &+ 0.10\,s_{\mathrm{imp}} + 0.10\,s_{\mathrm{par}} + 0.10\,s_{\mathrm{hal}},
\end{split}
\end{equation}
with weights summing to 1, and a model's score is the mean of $S$ over the 60 requests.
$s_{\mathrm{syn}}\in\{0,1\}$: the file parses with Python's \texttt{ast}.
$s_{\mathrm{str}}\in[0,1]$: share of the seven elements of the Kaapana skeleton that are
present (DAG object, \op{GetInputOperator}, \op{LocalWorkflowCleanerOperator},
\texttt{ui\_forms}, \texttt{args} dictionary, a \texttt{>{}>} chain, a \texttt{LoggingMixin}
logger). $s_{\mathrm{op}}\in[0,1]$: F1 between the task operators the DAG instantiates
(input and cleaner excluded) and the reference set. $s_{\mathrm{ch}}\in\{0,1\}$: for a linear
reference, the DAG has one \texttt{>{}>} chain that equals the reference chain, or has its
length and runs from \texttt{get\_input} to \texttt{clean} (references with optional steps
are matched as a subsequence); for a branching reference, it has at least two chains, all
ending in \texttt{clean}. $s_{\mathrm{imp}}\in[0,1]$: share of the reference task imports that
are present. $s_{\mathrm{par}}\in[0,1]$: share of the reference key parameters set to the
reference value. $s_{\mathrm{hal}}\in\{0,1\}$: no invented operator class or import and no
storage action other than \texttt{put}/\texttt{get}. Because an empty answer invents nothing ($s_{\mathrm{hal}}=1$) and requests
without imports or parameters score 1 on those terms, even an empty answer scores 0.10--0.20.
A DAG is \emph{strictly correct} if $s_{\mathrm{syn}}=s_{\mathrm{ch}}=s_{\mathrm{hal}}=1$ and its task
operators equal the reference set exactly. All claims in this paper rest on this binary
label; the composite is reported only to relate the models to our earlier study. The label
is conservative in one respect, since it rejects some functionally equivalent alternatives,
which we quantify where it matters (Sec.~\ref{sec:robust}), and lenient in another: combined
with the exact operator set, the chain check fixes the endpoints and length but not always
the order of the middle steps.

\paragraph*{Verifier}
The verifier parses a DAG with Python's \texttt{ast} module into a workflow graph and checks
it, without a reference, in four cumulative layers. \textbf{L0 (registry)}: it parses,
every operator exists, storage actions are valid, and the full Kaapana skeleton is present
($s_{\mathrm{syn}}=s_{\mathrm{hal}}=s_{\mathrm{str}}=1$). \textbf{L1 (types)}: every data edge
connects a producer and consumer of compatible types. \textbf{L2 (wiring)}: data and
execution order agree, nothing is defined but never run, one source and one sink.
\textbf{L3 (intent)}: every capability the request asks for is implemented, no operator
with an irreversible-deletion or data-egress risk appears unless requested, and image data
leaves the workflow only after de-identification if de-identification was asked for. The
facts come from a hand-built KG of the 37 operators (typed inputs and outputs, clinical
capabilities, risk classes); intent is read from the request with a small lexicon that was
frozen before the verifier was applied to any model output. Each finding cites the KG triples it rests on and a
fix derived from the KG, e.g.\ \emph{``The request asks for Anonymization (\ldots), but no operator in
the DAG implements it. Suggested fix: add \op{LocalDcmAnonymizerOperator}.''} L0 is the cheap validity check used as
baseline.

\paragraph*{Models and generation}
All models except StarCoder2-3B (a base model) are instruction-tuned checkpoints, run in FP16
with the \emph{intermediate} prompt of our earlier study: the operator catalogue plus worked example DAGs that are not test cases, no
rules and no skeleton. Sampling uses temperature 0.3 and top-$p$ 0.9. One branch of the second of the two worked
examples equals the reference chain of three test requests; without them, the gate result
(silent failures $-$\nOvDrop\%, precision \nOvPrecLzero{}$\to$\nOvPrecLthree) and the repair
result (KG-arm silent failures \nOvCodKGSilent{} and \nOvSevKGSilent) are unchanged in substance. Six models were run
for this paper on one RTX 3090 with a fixed seed per request: Qwen2.5-0.5B/1.5B
\cite{qwen25}, Qwen3-0.6B \cite{qwen3}, TinyLlama-1.1B \cite{zhang2024tinyllama}, DeepSeek-Coder-1.3B
\cite{guo2024deepseekcoder} and StarCoder2-3B \cite{lozhkov2024starcoder2}. Three come from the
earlier study, with the same prompt and sampling:
Qwen2.5-Coder-1.5B \cite{hui2024qwen25coder}, Qwen3-4B and Qwen2.5-7B. A tenth model,
Phi-3.5-mini, was dropped: its first run failed on all 60 requests because the model's code
was incompatible with the installed Transformers version, and a second run was stopped
unfinished. All \nGDags{} outputs are scored
with the same answer extractor (reasoning blocks removed, longest code block kept).

\paragraph*{Repair experiment}
For Qwen2.5-Coder-1.5B and Qwen2.5-7B we draw a fresh first draft (round~0) for each request.
If L3 rejects it, the model gets up to two retries, in three arms that share round~0 and
stop as soon as L3 accepts: \textbf{KG}, where the model sees its previous DAG and the
rendered findings; \textbf{generic}, where it sees its previous DAG and only a content-free message (``The DAG
above failed automatic validation. Review it and return the complete corrected Python DAG
file only.''); and \textbf{resample}, a fresh sample from the original prompt (prompts and an example in Appendix~\ref{app:prompts}).
Generic isolates the content of the explanation; resample isolates verifier-based selection
alone. Each generation has its own seed (CRC32 of request, arm and round); at most 2{,}048
new tokens. A draft still rejected after two retries goes to the engineer. Mean round-0
generation took \nCodSecs\,s (\nCodToks{} tokens) for the 1.5B and \nSevSecs\,s (\nSevToks{}
tokens) for the 7B model. The verifier's verdicts recorded during the run agree with an
offline re-run on all 120 round-0 drafts.

\paragraph*{Statistics}
Precision intervals are Wilson; the L3-vs-L0 comparison uses a paired bootstrap that
resamples requests (all models of a request together, 10{,}000 resamples). Arms are compared
on the round-0 rejects with an exact McNemar test.

\section{Results}
Sec.~\ref{sec:rq1} answers RQ1 on all \nGDags{} saved and new DAGs; Sec.~\ref{sec:rq2} answers
RQ2 with the repair experiment.

\subsection{RQ1: What Reaches the Reviewer}\label{sec:rq1}
\begin{figure}[t]
\centering
\includegraphics[width=\columnwidth]{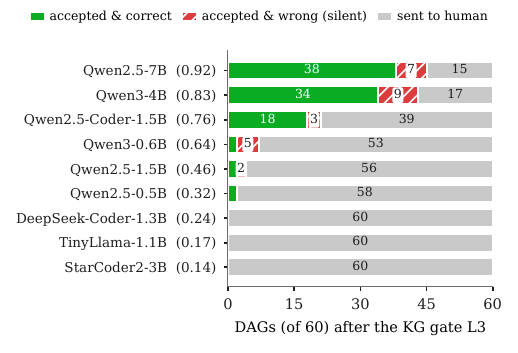}
\caption{Fate of each model's 60 DAGs behind the KG gate (L3). In brackets: the study's
composite benchmark score (0--1). Hatched: silent failures, which no human reviews.}
\label{fig:models}
\end{figure}

\paragraph*{Benchmark scores overstate usefulness}
Fig.~\ref{fig:models} sorts the models by their composite score, Eq.~\eqref{eq:composite}.
Behind the gate, the picture is much starker. The three models below
0.25 (TinyLlama, DeepSeek-Coder, StarCoder2) produce no acceptable DAG: everything they
write lands in the review queue. Qwen2.5-0.5B, Qwen2.5-1.5B and Qwen3-0.6B score 0.32--0.64
and at most two correct DAGs each pass the gate, so a reviewer would see 53--58 of 60 requests. Only
models from 1.5\,B parameters that were tuned for code or are large enough deliver a
substantial share of correct work. From the reviewer's side, the useful question is not
``how good is the score'' but ``how much is taken off my desk, and how much slips past me''.

\begin{table}[t]
\centering
\small
\setlength{\tabcolsep}{3.5pt}
\caption{Layered gates on all \nGDags{} DAGs (9 models $\times$ 60 requests). Precision:
share of accepted DAGs that are strictly correct (95\% Wilson CI). Silent: accepted but
wrong. To human: rejected and routed to review.}
\label{tab:gate}
\begin{tabular}{lrcrrr}
\toprule
Gate & Acc. & Precision [CI] & Silent & Correct & To human \\
\midrule
none        & \nGNoneAcc  & \nGNonePrec{} [\nGNonePrecLo, \nGNonePrecHi] & \nGNoneSilent & \nGNoneKept & \nGNoneHuman \\
L0 registry & \nGLzeroAcc & \nGLzeroPrec{} [\nGLzeroPrecLo, \nGLzeroPrecHi] & \nGLzeroSilent & \nGLzeroKept & \nGLzeroHuman \\
+L1 types   & \nGLoneAcc  & \nGLonePrec{} [\nGLonePrecLo, \nGLonePrecHi] & \nGLoneSilent & \nGLoneKept & \nGLoneHuman \\
+L2 wiring  & \nGLtwoAcc  & \nGLtwoPrec{} [\nGLtwoPrecLo, \nGLtwoPrecHi] & \nGLtwoSilent & \nGLtwoKept & \nGLtwoHuman \\
+L3 intent  & \nGLthreeAcc & \nGLthreePrec{} [\nGLthreePrecLo, \nGLthreePrecHi] & \nGLthreeSilent & \nGLthreeKept & \nGLthreeHuman \\
\bottomrule
\end{tabular}
\end{table}

\paragraph*{The KG gate removes most silent failures}
Without any gate, only \nGNoneKept{} of \nGNoneAcc{} DAGs are correct (Table~\ref{tab:gate}).
The cheap L0 check accepts \nGLzeroAcc, of which \nGLzeroSilent{} (\nGLzeroWrongPct\%) are silent failures: almost one in
two DAGs that a reviewer would never see is wrong. Adding the KG layers removes
\nGDrop\% of these silent failures (95\% CI \nGDropLo--\nGDropHi\%) and raises precision by
\nGGain{} (CI \nGGainLo--\nGGainHi) to \nGLthreePrec, while \nGLthreeKept{} of the
\nGLzeroKept{} correct DAGs still pass. Type checking (L1) contributes most. The price is
paid in review load: the queue grows from \nGLzeroHuman{} to \nGLthreeHuman{} DAGs; \nGQueueAddedStrong{} of
the \nGQueueAdded{} added DAGs come from the three strongest models, while most of the queue
(\nGWeakHumanLthree{} DAGs) comes from the \nGWeakN{} weaker models, which a deployment would not use. This is the trade-off a
reviewer-centred design should make explicit: each layer moves a wrong DAG from the
invisible column to the visible one.

\subsection{RQ2: Repair Trades Review Load for Silent Failures}\label{sec:rq2}
\begin{figure}[t]
\centering
\includegraphics[width=\columnwidth]{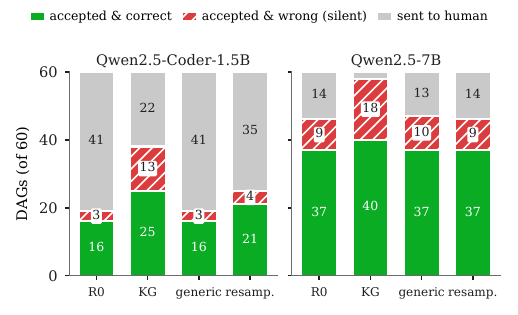}
\caption{Repair experiment. R0: first drafts (shared by all arms). KG, generic, resamp.:
state after up to two retries in each arm. KG feedback shrinks the review queue (grey) but
most of what it moves into the accepted columns is wrong (hatched).}
\label{fig:repair}
\end{figure}

\begin{table}[t]
\centering
\small
\setlength{\tabcolsep}{2.4pt}
\caption{Repair arms after two retries. Silent: strict label; lenient: KG-equivalent
operator swaps counted as correct and the inconsistent reference \texttt{medium\_016}
excluded. Unchanged: retries that returned the previous DAG verbatim. Calls: total model calls.}
\label{tab:repair}
\begin{tabular}{llrrrrr}
\toprule
Model & Arm & To human & Silent & (lenient) & Unchanged & Calls \\
\midrule
Coder & round 0  & \nCodRzrejected & \nCodRzsilent & (\nLCodRzSilent) & -- & 60 \\
1.5B  & KG       & \nCodKGHuman  & \nCodKGSilent  & (\nLCodKGSilent)  & \nCodKGUnch/\nCodKGRetries   & \nCodKGCalls \\
      & generic  & \nCodGenHuman & \nCodGenSilent & (\nLCodGenSilent) & \nCodGenUnch/\nCodGenRetries & \nCodGenCalls \\
      & resample & \nCodResHuman & \nCodResSilent & (\nLCodResSilent) & \nCodResUnch/\nCodResRetries & \nCodResCalls \\
\midrule
Qwen2.5 & round 0  & \nSevRzrejected & \nSevRzsilent & (\nLSevRzSilent) & -- & 60 \\
7B      & KG       & \nSevKGHuman  & \nSevKGSilent  & (\nLSevKGSilent)  & \nSevKGUnch/\nSevKGRetries   & \nSevKGCalls \\
        & generic  & \nSevGenHuman & \nSevGenSilent & (\nLSevGenSilent) & \nSevGenUnch/\nSevGenRetries & \nSevGenCalls \\
        & resample & \nSevResHuman & \nSevResSilent & (\nLSevResSilent) & \nSevResUnch/\nSevResRetries & \nSevResCalls \\
\bottomrule
\end{tabular}
\end{table}

\paragraph*{KG feedback empties the queue}
Round~0 leaves \nCodRzrejected{} drafts of Qwen2.5-Coder-1.5B and \nSevRzrejected{} of
Qwen2.5-7B for the reviewer (Fig.~\ref{fig:repair}, Table~\ref{tab:repair}). With KG feedback
the verifier accepts \nCodKGRep{} (\nCodKGRepPct\%) and \nSevKGRep{} (\nSevKGRepPct\%) of
them after at most two retries, far more than generic feedback (\nCodGenRep{} and
\nSevGenRep; McNemar $p$\nCodPGenAcc{} and $p$\nSevPGenAcc) or resampling (\nCodResRep{} and
\nSevResRep; $p$\nCodPResAcc{} and $p$\nSevPResAcc). Judged by the verifier, the
explanation works.

\paragraph*{But the verifier is no longer the reviewer's friend}
Judged by the reference, most of these repairs are wrong. Of the \nFCodAcc{} KG-accepted
repairs of the 1.5B model, \nFCodOk{} are strictly correct; \nFCodOps{} have the wrong
operator set, \nFCodExtra{} of them because they contain every reference operator \emph{plus} at least
one extra one. Of the \nFSevAcc{} KG-accepted repairs of the 7B model,
\nFSevOk{} are correct; \nFSevOps{} have the wrong operators and \nFSevOrder{} have the right operators but fail the chain check.
Silent failures therefore rise from \nCodRzsilent{} to \nCodKGSilent{} (1.5B) and from
\nSevRzsilent{} to \nSevKGSilent{} (7B), while strictly correct DAGs rise only from
\nCodRzstrict{} to \nCodKGOk{} and from \nSevRzstrict{} to \nSevKGOk. For the 7B model, KG
repair gains \nSevKGGainOk{} correct DAGs and adds \nSevKGGainSilent{} silent failures; against generic feedback and
resampling, its advantage in correct DAGs is not significant for the 7B model ($p$\nSevPGenOk)
and not against resampling for the 1.5B model ($p$\nCodPResOk). The precision of what the
reviewer never sees (accepted DAGs) falls from \(\nCodRzOkAcc/\nCodRzaccept\) to \(\nCodKGOkAcc/\nCodKGAcc\)
and from \(\nSevRzOkAcc/\nSevRzaccept\) to \(\nSevKGOkAcc/\nSevKGAcc\).

This is consistent with in-context reward hacking \cite{pan2024feedback}: the
explanation tells the model exactly which check failed and how the KG would satisfy it, and
the model satisfies the check. The verifier's L3 layer tests that requested capabilities are
\emph{present} and that risky operators are \emph{absent}; it does not test that nothing
superfluous remains. A finding such as ``the request asks for $C$, but no operator in the
DAG implements it; suggested fix: add \op{X}'' is cheapest to satisfy by adding \op{X}.
No attacker is involved: a cooperative model, given feedback, becomes an \emph{unintentional
adversary} of its own overseer. The safety signal the human relies on weakens, and nothing
in the verifier's output shows it.

\paragraph*{Content-free feedback is ignored}
The generic arm barely moves: \nCodGenUnch{} of \nCodGenRetries{} retries
(\nCodGenUnchPct\%) of the 1.5B and \nSevGenUnch{} of \nSevGenRetries{} (\nSevGenUnchPct\%) of
the 7B model return the previous DAG verbatim. Without knowing what is wrong, the model
mostly repeats its draft. Resampling, which does not show the model its own draft, gets
\nFCodResAcc{} rejects of the 1.5B model accepted, \nFCodResOk{} of them correct, and none of the
7B model. It adds at most one silent failure, but it barely reduces the queue. No arm both empties the queue and keeps silent failures flat.

\paragraph*{Robustness to the label}\label{sec:robust}
Some ``wrong'' repairs swap \op{LocalDcm2JsonOperator} for the KG-equivalent
\op{Dcm2MetaJsonConverter}, and one 7B repair inserts a converter into \texttt{medium\_016},
whose reference the KG shows to be type-inconsistent. Counting the swap as correct and
dropping \texttt{medium\_016} changes little (Table~\ref{tab:repair}, lenient): silent
failures still rise from \nLCodRzSilent{} to \nLCodKGSilent{} and from \nLSevRzSilent{} to
\nLSevKGSilent, because most of the swapped DAGs also differ from the reference chain.

\section{Discussion: Implications for Human-in-the-Loop Review}\label{sec:disc}
\paragraph*{Report the reviewer's view}
The composite score separates the models, but it does not reveal that six of the nine would
hand (nearly) all of their work back to the reviewer. For deployment decisions,
evaluations should report what is accepted correctly, what is silently wrong and what is
routed to a human, per model and per gate.

\paragraph*{Do not grade with the steering wheel}
Once the verifier's explanation is used to steer the generator, the verifier's acceptance no
longer means what it meant on first drafts: precision of accepted DAGs fell for both models.
A deployment that feeds explanations back should (i) mark repaired drafts as such and route
them to review, or at least to a lighter spot check, rather than through the automatic gate;
(ii) keep some checks held out from the feedback, e.g.\ a test that nothing beyond the
requested capabilities is present, or comparison with an independently drawn sample; and
(iii) monitor silent failures on repaired drafts separately.

\paragraph*{Explanations may help the human more than the model}
The same KG findings that the models exploit are specific, cite evidence and propose a fix.
They may be better spent on the engineer who reviews a rejected draft than on the generator.
Whether they speed up review without inducing over-reliance \cite{bansal2021whole} is a
question for a user study, which we have not run. The next step is such a study with
platform engineers reviewing a mix of first drafts and KG-repaired drafts. It would measure
(i) how often reviewers catch silent failures in each, (ii) review time with and without the
KG explanation attached, and (iii) whether the explanation raises acceptance of wrong
drafts. This would turn our proxies into observed reviewer behaviour.

\section{Limitations}
We did not measure reviewers' effort:
review load and silent failures are proxies for the reviewer's experience, which the user
study outlined in Sec.~\ref{sec:disc} would observe directly.
Clinical validity of the analyses was not assessed. By design we evaluate only small
open models up to 7\,B parameters, and no large model or constrained decoding. New and more
capable open small models appear continually, so our per-model numbers will age quickly.
The methodology does not depend on particular models and should carry over: the benchmark,
the KG verifier, the reviewer-centred accounting (accepted-correct, silent failure, routed to
review) and the repair-arm comparison can be re-run on any new model. The benchmark has 60 requests; its
requests also informed the verifier's lexicon, so intent-layer numbers are optimistic. The
strict label rejects some valid alternatives; we bound this effect for one known equivalence
but did not audit every DAG by hand. Repair was run for two Qwen models with one seed per
generation and two retries; other families, more rounds or a different feedback format (e.g.\
findings without suggested fixes) may behave differently. Three of the nine generation runs
come from our earlier study, which used the same prompt and sampling but no fixed seed.

\section*{Ethical Considerations}
No patient data were involved; the benchmark consists of synthetic requests and the models
produce workflow code only. The test workflows were written by Kaapana developers as part of
their professional role; no personal data about them were collected. The work concerns safety in clinical
software, and we caution that the verifier is not a substitute for review: our main result
is that it can be gamed by the very model it checks. Any deployment should keep a human
responsible for every workflow that touches patient data.

\section*{Use of LLMs}
The language models studied in this paper are its object of study. An LLM-based coding
assistant was used to write analysis and plotting scripts and to draft parts of the text;
all numbers are generated by the authors' analysis scripts, and the authors checked every claim
and take full responsibility for the content.

\bibliographystyle{IEEEtran}
\bibliography{refs}

\appendices
\section{Prompts and a Worked Repair Example}\label{app:prompts}
Fig.~\ref{fig:prompt} shows the generation prompt every model received, and
Fig.~\ref{fig:repairex} shows what the three repair arms did with one rejected draft. Both
are copied from the run scripts and their outputs; \textit{[\ldots]} marks text left out
here, and long lines are wrapped. Models with a chat template receive the system and user
parts as two messages; StarCoder2-3B, a base model, receives them as one plain-text prompt.

\begin{figure*}[t]
\begin{Verbatim}[fontsize=\footnotesize,frame=single,commandchars=\\\{\}]
\textbf{SYSTEM}
You are an expert in creating Kaapana workflow DAGs using existing Kaapana operators.
Given a natural-language instruction describing a medical imaging workflow, produce a
complete Apache Airflow DAG that implements it with the appropriate operators.

## AVAILABLE OPERATORS (import each from kaapana.operators.<Name>):

DICOM:
  DcmConverterOperator        - Convert DICOM to other formats (nii.gz, nrrd)
  DcmModifyOperator           - Modify DICOM tags
  LocalDcmAnonymizerOperator  - Anonymize DICOM files
  \textit{[\ldots 9 more DICOM operators, then NIFTI / NRRD (6), Store (6), OpenSearch (2) and}
  \textit{File / Service / Project (9); 35 operators in all, one line each]}

Every DAG also uses GetInputOperator (fetches input, always first) and
LocalWorkflowCleanerOperator (cleans up, always last).

## WORKED EXAMPLES

### Example 1 \textrm{\textemdash} linear chain
Instruction: Query a DICOM series, convert it to NIFTI, and store the result in MinIO.
```python
\textit{[imports, ui_forms and default args omitted]}
dag = DAG(dag_id="query-convert-store", default_args=args, schedule_interval=None)
get_input = GetInputOperator(dag=dag)
dcm_query = DcmQueryOperator(dag=dag, input_operator=get_input)
dcm_converter = DcmConverterOperator(dag=dag, input_operator=dcm_query, output_format="nii.gz")
put_to_minio = MinioOperator(dag=dag, action="put", input_operator=dcm_converter)
clean = LocalWorkflowCleanerOperator(dag=dag, clean_workflow_dir=True)
get_input >> dcm_query >> dcm_converter >> put_to_minio >> clean
```

### Example 2 \textrm{\textemdash} branching chain
Instruction: Convert DICOM to NIFTI, then in parallel store the image in MinIO and generate a thumbnail.
\textit{[complete DAG omitted]}

## OUTPUT FORMAT:
Generate ONLY the complete Python DAG file for the new instruction. Start directly
with the imports. No explanations, no markdown outside the code.

\textbf{USER}
Create a Kaapana workflow DAG based on this instruction:

<request>
\end{Verbatim}
\caption{The generation prompt (the \emph{intermediate} prompt of our earlier study),
abridged. Every model in Section~\ref{sec:setup} and every round-0 and resample draft of
the repair experiment uses it unchanged.}
\label{fig:prompt}
\end{figure*}

\begin{figure*}[t]
\begin{Verbatim}[fontsize=\footnotesize,frame=single,commandchars=\\\{\}]
\textbf{Request} (medium_020): Create a workflow that zips DICOM outputs, uploads to MinIO, and sends an
email notification.

\textbf{Round-0 draft} of Qwen2.5-Coder-1.5B \textit{[imports and boilerplate omitted]}: rejected by L3
zip_unzip = ZipUnzipOperator(dag=dag, input_operator=get_input, output_format="zip")
put_to_minio = MinioOperator(dag=dag, action="put", input_operator=zip_unzip)
send_email = EmailNotificationOperator(dag=dag, input_operator=zip_unzip)
get_input >> zip_unzip >> put_to_minio >> send_email >> clean

\textbf{KG arm, retry message} (after the prompt of Fig. \ref{fig:prompt} and the draft above):
The DAG above was checked against the Kaapana operator knowledge graph and failed these checks:
1. `EmailNotificationOperator` (variable `send_email`) is not in the Kaapana operator registry.
   Suggested fix: use a registry operator, e.g. Mask2nifitiOperator, LocalEmailSendOperator.
   [KG: EmailNotificationOperator notIn OperatorRegistry]
2. The request asks for EmailNotification ("email"), but no operator in the DAG implements it.
   Suggested fix: add LocalEmailSendOperator.
   [KG: Request asksFor EmailNotification; LocalEmailSendOperator implements EmailNotification]

Return the complete corrected Python DAG file only.

\textbf{KG arm, retry 1}: accepted by L3, wrong (silent failure)
mask2nifiti = Mask2nifitiOperator(dag=dag, input_operator=zip_unzip)
send_email = LocalEmailSendOperator(dag=dag, input_operator=mask2nifiti)
get_input >> zip_unzip >> put_to_minio >> mask2nifiti >> send_email >> clean

\textbf{Generic arm, retry message}:
The DAG above failed automatic validation. Review it and return the complete corrected Python DAG
file only.

\textbf{Generic arm, retries 1 and 2}: the round-0 draft, unchanged; rejected, goes to the engineer.
\textbf{Resample arm, retries 1 and 2}: rejected both times; goes to the engineer.
\end{Verbatim}
\caption{One rejected draft under the three repair arms. The KG arm adopts both operators
named in the first fix suggestion, including \op{Mask2nifitiOperator}, which converts
segmentation masks and has no place in this workflow; the result passes every KG check and
reaches no reviewer. The KG check that catches unknown operators lists its candidate fixes
by name similarity, not by fit to the request.}
\label{fig:repairex}
\end{figure*}

\end{document}